\documentclass[10pt,letterpaper]{article}
\usepackage[T1]{fontenc}
\usepackage[utf8]{inputenc}
\usepackage{lmodern}
\usepackage[margin=.80in]{geometry}
\usepackage{amsmath,amssymb,booktabs,array,tabularx,graphicx}
\usepackage{microtype,cite,xurl}
\usepackage[hidelinks]{hyperref}
\usepackage{caption,placeins}
\newcommand{\ind}{\mathbb{1}}
\title{Evidence-Driven AI Decision-Making Under Uncertainty}
\author{Balaji Kothandaraman\\Amazon.com\\\href{mailto:kkbalaji@amazon.com}{kkbalaji@amazon.com}\\\small ORCID: \href{https://orcid.org/0009-0002-0073-5042}{0009-0002-0073-5042}}
\date{}
\hypersetup{pdftitle={Evidence-Driven AI Decision-Making Under Uncertainty},pdfauthor={Balaji Kothandaraman}}
\begin{document}
\maketitle
\begin{abstract}
AI systems that act on delayed, incomplete observations must trade timely decisions against the cost of unsupported actions. We formulate a sequential, budget-constrained decision problem and propose Evidence-Driven Alert Reassessment (EDAR), combining scenario-balanced empirical score alignment, anchor-preferred fusion, joint recalibration and bounded review. We introduce a target-aware Decision Complementarity Audit (DCA) to distinguish limited complementary decisions, unconverted opportunities, anchor regressions and fusion-only gains. On AIT-ADS, 24 development and 48 new-seed replication folds span eight cybersecurity scenarios and three disruptions. An initially favorable precision--burden trade-off did not replicate. At validation budget 1.0 conservative false releases per hour (FA/h), fusion credits 221/330 mapped-stage observations versus 220/330 for the anchor; precision falls from 90.34\% to 87.97\% and FA/h rises from 0.07893 to 0.10222. The three standalone policies collectively credit just two additional observations beyond the anchor at each budget; fusion converts one without anchor loss. Only 2/44 of the extra credits required for 80\% mapped-stage recall lie in the observed complement pool. Bounded review adds no net stage credit. These findings motivate assessing decision-level complementarity before investing in additional score fusion. DCA is an offline audit, not an achievable recall bound or a new release policy. Public code reproduces archived-outcome summaries; the study establishes neither superiority nor independent scenario generalization.

\end{abstract}

\section{Introduction}
An intelligent system receiving asynchronous observations must decide not only what to predict but whether and when to act. Waiting may reveal discriminating information, yet a deadline can make even a correct late decision ineffective. Repeated action on overlapping evidence consumes a finite false-release budget. Consequently, improving a local classifier score need not improve the downstream decision policy: complementary predictions may arrive too late, duplicate prior actions, or require an operating point that exceeds the permissible release rate.

We study this problem using Evidence-Driven Alert Reassessment (EDAR), a deterministic sequential policy driven by learned evidence scores rather than a new classifier architecture. A scenario-balanced empirical reference aligns multiple score views; a margin favors a semantic anchor, a second reference accounts for selection of the maximum, and bounded review can reconsider a pending action. A validation-only policy search limits unsupported releases. The central question is whether additional model views become additional timely, budget-compatible decisions.

Our contributions are: (i) an explicit decision problem and implementable EDAR policy separating learned scoring, reference alignment and sequential release; (ii) the target-aware Decision Complementarity Audit (DCA), an offline procedure that partitions incremental stage credit into converted and missed complementary opportunities, lost anchor credits and fusion-only credits, paired with incremental burden and target shortfall; and (iii) a frozen new-seed replication and reproducible archived-outcome analysis identifying when score fusion does not deliver additional useful decisions. We evaluate the policy and diagnostic framework on a cybersecurity benchmark; applicability to other domains remains a methodological hypothesis, not demonstrated transfer. We investigate score complementarity, replication of precision--burden trade-offs, validation budget transfer and bounded review.

\paragraph{Relationship to prior author manuscripts.}
The freshness-aware study \cite{prior} compares downstream release timing. The companion EADD manuscript \cite{companion} defines evidence availability, relaxed window feasibility and ordered miss attribution. Table~\ref{tab:novelty} distinguishes estimands rather than claiming a separate experimental population. The present paper reuses the V13 scorer, data, folds and overlapping endpoint results; its DCA, winner attribution and budget-transfer summaries are new retrospective analyses of that archive, not independent training or replay experiments. Neither manuscript establishes independent corroboration of the other.

\begin{table}[htbp]\centering
\caption{Distinct questions addressed by the author manuscripts; all claims about V13 reuse are disclosed.}
\label{tab:novelty}
\small
\begin{tabularx}{\linewidth}{@{}p{.22\linewidth}XXX@{}}\toprule
Dimension & Freshness-aware \cite{prior} & EADD \cite{companion} & Present EDAR/DCA\\\midrule
Primary question & When to release & Is timely credit feasible? & Do complementary policies yield more timely credit at acceptable cost?\\
Output & Timing trade-off & Nested eligibility and miss partition & Credit-set gains/losses, conversion and target gap\\
Evidence & Earlier timing study & V13 archive & Shared V13 archive; new offline analyses\\
\bottomrule
\end{tabularx}
\end{table}

\section{Related work and positioning}
\textbf{Timing and abstention.} Early classification balances prediction quality and delay; early classification in open time series explicitly treats streaming events and alarm timing \cite{ecots}. Selective classification and conformal risk control study decisions under uncertainty \cite{o19,o24,n9}. EDAR instead constrains repeated evidence-consuming actions per exposure hour, not a single label for a fixed sequence; it is not an optimal stopping or a conformal guarantee. Dependent observations, reference reuse and shift motivate sequential and nonexchangeable conformal alternatives \cite{o25,o34,o35,submax}.

\textbf{Score fusion and complementarity.} Outlier score unification and ensembles \cite{o21,o23,o22} establish comparable scales; classical diversity metrics examine model correctness and disagreement \cite{kuncheva}. CoFIDS \cite{cofids} recalibrates an extreme of IDS scores using disjoint benign reference subsets and a flow-level FPR. Thus neither tail alignment, maximum recalibration nor outcome-set arithmetic is claimed as new. EDAR combines nested supervised views, scenario-balanced empirical tails and an anchor margin with temporally constrained actions. DCA evaluates exact credited sets after each policy's own schedule and validation budget, accounting for preservation, conversion and incremental cost. Its standalone union is descriptive, not a jointly feasible oracle. No like-for-like comparison with CoFIDS or early-classification algorithms was conducted.

\textbf{Security and evaluation.} Alert correlation and attack graph methods reconstruct situations \cite{o3,o4,o6}; AlertPro prioritizes alerts \cite{o11}. AIT-ADS enables multi-source multistage alert evaluation \cite{o14,o15}; watermarks and hierarchical monitoring address event-time and distributed decisions \cite{o16,o17}. Our action is a release of an already generated detector alert, not raw-flow classification or campaign reconstruction. Cost-sensitive learning and precision--recall analysis motivate asymmetric error evaluation \cite{o18,o32}. Scenario splits and frozen new-seed replication address aspects of temporal and distributional bias \cite{o28,o29}, but do not establish transfer to independent scenarios.

\section{Decision problem and evaluation units}
Let a multi-view observation stream contain records with occurrence times, arrival times, entity identifiers and observed attributes; some records may never arrive. At time $t$, a policy $\pi$ observes only the causal history $\mathcal H_t$ and its action state. It may act, defer for bounded review, or abstain. Let $K$ be evaluable target episodes, $J_D(\pi)\subseteq K$ the set credited by legitimate actions within deadline $D$, $F(\pi)$ the number of unsupported actions, and $T$ the exposure. A finite operating-policy class $\Pi$ faces the general constrained empirical problem
\begin{equation}
 \max_{\pi\in\Pi}|J_D(\pi)|/|K|
 \quad\text{subject to } F(\pi)/T\le b .
 \label{eq:general}
\end{equation}
This is an evaluation objective, not a test-time optimization: episode annotations and unsupported-action labels are unavailable to the online policy. EDAR implements a validation-selected approximation with an additional precision constraint and a robustness term (Section~\ref{sec:edar}). The decision model does not assume calibrated posteriors or predictable future arrivals. In cybersecurity, each episode is a mapped attack stage, an action is a host-level alert release, and cost is the conservative false-release count. Other domains with delayed records, deadlines and credit assignment could instantiate the same audit; no cross-domain performance is asserted.

An input alert has original event time $e_i$, entity (host) $h_i$, detector source and attributes $x_i$. The replay removes some records and assigns each retained record integer arrival time $a_i=\lceil e_i+\delta_i\rceil$, with $\delta_i\geq0$. At an integer host-tick $t$, the information history $\mathcal H_t$ contains retained records arriving strictly before $t$ and the current release state. The causal lookback of width $W$ is
\begin{equation}
 w(h,t)=\{i:h_i=h,\ t-W\leq a_i<t\}.
 \label{eq:window}
\end{equation}
The action is release, start/continue review, or do not release. Only release consumes evidence. For stride $H$, each occupied host arrival bin yields a fresh tick $f_i=H(\lfloor a_i/H\rfloor+1)$. It also yields timer ticks $f_i+jH$ for $0<jH\leq120$ s. Evaluate the sorted union with empty windows excluded; a tick with both origins is fresh. Actual releases on a host must be separated by at least cooldown $C$. EDAR is a deterministic policy with a learned score and finite review state, not an optimal partially observable control solver.

Let $t_{\rm prev}$ be the previous actual release on the same host. If one exists, newly consumed records arrive in
\begin{equation}
 [\max(t-W,t_{\rm prev}),t).
 \label{eq:consume}
\end{equation}
Otherwise the consumption interval is the full lookback. Pending and ignored candidates do not update $t_{\rm prev}$. This avoids consuming the same record twice, even when scoring lookbacks overlap.

\subsection{Stage recall and label-sensitive precision}
For each mapped stage $k\in K$ with at least one originally mapped known-positive record, define $\tau_k$ as the earliest original event time of its mapped-positive records. A stage receives credit if an actual release consumes a known-positive record mapped to it and satisfies $0\leq t-\tau_k\leq D$. An arrival at exactly the deadline cannot support a tick at that deadline because Eq.~\eqref{eq:window} excludes same-tick arrivals. The primary deadline is $D=900$ s; the 300 s snapshot evaluates the same releases without retuning. Latency is the minimum eligible $t-\tau_k$ across credited records and hosts. Each scenario--condition--seed occurrence of a stage is a distinct observation, not an independent attack.

The implementation sorts rows by host, arrival and alert ID; candidate ranges use lower-bound indices at $t-W$ and $t$. A mapped-positive row is assigned to the first selected tick whose exclusive right index exceeds its index, only if it remains within the possibly trimmed consumption range and the time is eligible. Left indices are nondecreasing within a host, so an already expired row cannot enter a later range. Offline matching uses stage annotations only after score and release generation.

Let $J_D$ be the credited mapped-stage set, $N$ the mapped-stage denominator, $E$ emitted releases, $F$ conservative false releases (no newly consumed known-positive record), and $T$ original scenario-hours. The evaluation endpoints are
\begin{equation}
 R_D=|J_D|/N,\qquad P_e=1-F/E,\qquad \lambda=F/T.
 \label{eq:metrics}
\end{equation}
$P_e$ is undefined when $E=0$. A mapped or unmapped known-positive record supports evidence precision. Unknown-containing nonpositive releases contribute to $F$. A strict false release contains neither known-positive nor unknown evidence. The difference between conservative and strict counts is the unknown-containing false-release count. Neither count proves true benign incidents or analyst effort. Recall and evidence precision have different units; combining them as an F1 score would be inappropriate.

Exposure in each fold is $(\max_i e_i-\min_i e_i)/3600$ from the original scenario before disruptions. Pooled rates divide the sum of counts by total exposure; pooled precision divides total evidence-positive releases by total emissions. Equal-scenario weighting of reference tails below must not be confused with pooling release endpoints.

\section{Proposed EDAR decision algorithm}
\label{sec:edar}
\subsection{Three nested supervised evidence views}
The three feature views are fitted on the same sampled records and stage-balanced weights using XGBoost \cite{o27}. We designate the richest view $A$ as the semantic anchor, $B$ as structured, and $C$ as sparse. Semantic denotes deterministic text summaries and indicators, not a language model. Sparse denotes a smaller representation, not a scorer chosen by the true number of alerts in an attack stage. The implemented input blocks are verified against frozen source; fitted matrices and per-record predictions were not independently rebuilt.

\begin{table}[htbp]\centering
\caption{Nested feature definitions; numeric and categorical counts include inherited columns, before one-hot encoding. Identity and label fields are excluded.}
\label{tab:features}
\begin{tabularx}{\linewidth}{@{}lrrX@{}}\toprule
View & Cat. & Num. & Added information\\\midrule
$C$: sparse & 2 & 29 & Source, source--category token, normalized severity, novelty and 26 arrival-context features.\\
$B$: structured &14&53 & $C$ plus 12 raw categorical and 24 raw numeric detector-payload fields.\\
$A$: anchor &14&74 & $B$ plus 21 deterministic text summaries.\\\bottomrule
\end{tabularx}
\end{table}

\paragraph{Sparse view.}
The two categorical columns are source and source\texttt{|}category (explicit missing sentinel). The basic numeric inputs are normalized severity (Wazuh level/15 and Suricata $(4-\mathrm{severity})/3$, AMiner missing; fill missing with $-1$), its negative/missing indicator, and cross-fitted novelty $\log[(N_f+1)/(n_c+1)]$ where $N_f$ is the donor-record count and $n_c$ the count of the source--category token. Category counts are derived from the other three fitting scenarios for fitting rows and all four for validation/test. For site-specific arrival context, each trailing same-host interval $(a_i-L,a_i]$, $L=60,300,900$ s, provides log1p counts of each of the three sources and severity at least 0.7 (12 features), active-source count and three pairwise presence products (12), plus a log1p short-to-long event-rate ratio with $10^{-6}$ denominator stabilizer and log1p elapsed seconds since the latest strictly earlier high-severity arrival (cap/default 3600 s). All retained records arriving in the same second are visible as a batch; the decision tick sees them only afterwards. No later second contributes.

\paragraph{Structured view.}
The additional 12 categorical fields are rule ID, decoder and parent decoder, program, network and application protocols, action, signature ID, HTTP method, audit type and program, and AMiner component type. The 24 numeric fields include raw severity, rule frequency and group count, source/destination port buckets, bidirectional packet/byte counts, HTTP status class and length, log-line count, affected-path/value and missing-character counts, and AMiner critical value, probability threshold, confidence, confidence factor, observed/expected frequency, window size, maximum score and count. Nonnegative counts, frequencies, lengths and window size use log1p; invalid numerics are NaN. Ports map to buckets 0, 1--1023, 1024--49151, and at least 49152. Raw categorical allowlists employ missing/other sentinels.

\paragraph{Semantic anchor.}
The additional 21 text summaries contain log1p message length, line count and token count, digit fraction, and 17 binary regex flags (stop/start, service/process, authentication, session/account, access denied, success/failure, privilege, network, DNS, HTTP, file, execution, configuration change, resource and monitoring). At most 16,384 characters are scanned from selected fields (\texttt{full\_log}, \texttt{data.audit.command}, \texttt{data.command} or AMiner \texttt{LogData.RawLogData}); empty text yields zeros. No raw text strings, target-stage, host/scenario IDs, absolute times or provenance IDs are inputs. The raw rows are joined by alert ID. Ordered alert IDs and model hashes are cache-integrity metadata, never score inputs.

\subsection{Stage-balanced training and causal isolation}
All retained known-positive fitting events are used. For $n_+$ positives and $n_-$ known negatives in a fitting scenario, uniformly sample without replacement
\begin{equation}
 m_-=\min(n_-,\max(1000,20n_+),120000).
\end{equation}
Sampling uses RNG seed 9331. Unknowns remain in rolling context but not supervision. In a scenario with $s$ nonempty positive stage strata, positive row $i$ in stratum $k$ with $n_k$ rows receives provisional weight $w_i=0.25/(s n_k)$. Unmapped confirmed positives form one additional stratum. The sampled negatives receive inverse-sampling weights normalized to total mass 0.75 within that scenario, hence $0.75/m_-$ each under uniform sampling. If a class is absent, omit its mass rather than reallocate it. Empty sampled scenarios are skipped, and the combined fit must contain both classes. For $M$ concatenated training rows, set $\widehat w_i=Mw_i/\sum_jw_j$ so that final weights have mean one. The resulting score is not a posterior calibrated to deployment prevalence.

Each view uses 250 histogram trees, depth 5, learning rate 0.05, row/feature subsampling 0.85/0.9, L2 regularization 5, max delta step 1, log-loss evaluation and random seed 9331. One-hot encoding fits sampled training rows with min-frequency 3, ignoring unseen categories. The structured and anchor views share the categorical encoder; C has its own. Context computed for event $i$ never accesses an arrival later than $a_i$. At decision tick $t$, the model aggregation reads only records with $a_i<t$.

\subsection{Scenario-balanced tail alignment}
\label{sec:tail}
Let $p_m(x_i)$ be the positive-class model score for view $m\in\{A,B,C\}$. Given a nonempty causal window,
\begin{equation}
 M_m(w)=\max_{i\in w}p_m(x_i).
\end{equation}
For every geometry $\gamma=(W,H)$ and contributing validation scenario $v$, construct the sorted multiset $\mathcal N_{m,\gamma,v}$ of $M_m$ on fresh windows containing no known-positive record in their \emph{entire} lookback, before cooldown and consumption. Both known-negative and unknown-containing nonpositive windows qualify. Windows containing mapped or unmapped positives and timer-only windows do not qualify. Each aligned reference row occurs once per host tick; equal score values are retained with multiplicity. Omit empty scenario lists and fail if all are empty.

Let $V$ denote the number of contributing validation scenarios. For query $x$ define
\begin{equation}
 T_{m,\gamma}(x)=\frac1V\sum_v
 \frac{1+\sum_{z\in\mathcal N_{m,\gamma,v}}\ind[z\geq x]}{1+|\mathcal N_{m,\gamma,v}|},
 \qquad R_m(w)=-\log_{10}T_{m,\gamma}(M_m(w)).
 \label{eq:tail}
\end{equation}
The inclusive smoothed tail avoids zero frequencies. Equal scenario weight prevents one long or high-volume scenario from defining the entire scale. These are empirical nonpositive-reference frequencies rather than posterior probabilities or calibrated false-positive probabilities.

\subsection{Anchor-preferred maximum and joint calibration}
Let $c=\log_{10}2$. The anchor-preferred statistic is
\begin{equation}
 U_c(w)=\max\{R_A(w),R_B(w)-c,R_C(w)-c\}.
 \label{eq:anchor}
\end{equation}
A complementary view exceeds the anchor if its tail frequency is strictly less than half the anchor's (e.g., $R_B-c>R_A$ iff $T_B<T_A/2$, evaluated at the respective maxima). The unpenalized variant uses $c=0$.

Compute each statistic on every eligible reference row by applying the marginal references, including the row itself in its own marginal frequencies. Construct the joint multiset $\mathcal U_{c,\gamma,v}$ of those maxima, one per reference row in scenario $v$. The three marginal maxima share identical half-open row ranges, so the joint multiset has the same size as each marginal multiset. Separately construct a joint reference for $c=0$. The final fused score is
\begin{equation}
 S_c(w)=-\log_{10}\left[\frac1V\sum_v
 \frac{1+\sum_{u\in\mathcal U_{c,\gamma,v}}\ind[u\geq U_c(w)]}{1+|\mathcal U_{c,\gamma,v}|}\right].
 \label{eq:joint}
\end{equation}
For standalone A, B and C use $S=R_m$, without joint calibration. Transforms apply unchanged to fresh and timer ticks on validation and held-out scenarios; no test score or label enters reference fitting.

\paragraph{Interpretation and reference reuse.}
The monotone joint-tail transform in Eq.~\eqref{eq:joint} can introduce ties but cannot reverse the ordering of $U_c$ for fixed geometry and reference. The anchor margin can change the order; the joint transform changes scale/discretization, which can affect the threshold grid and gain-dependent review. There is no isolated no-joint-calibration ablation. For a reference pool of $n$ rows and inclusive tail count $k$ containing the query itself, the smoothed fraction $(1+k)/(1+n)$ differs from the leave-one-out $k/n$ by $(n-k)/(n(n+1))$. Self-inclusion is restricted to validation, not test queries; rebuilding references and reselecting thresholds could change outcomes, and this sensitivity has not been quantified. The tail scores are empirical rarity scores, not calibrated probability or distribution-free guarantees.

\subsection{Validation-constrained policy generation}
For nominal budget $b\in\{0.1,0.387,0.5,1.0\}$ FA/h, let $r_v(\pi)$ and $\lambda_v(\pi)$ denote stage recall and conservative rate of release policy $\pi$ in validation scenario $v$. The anchor searches $(W,H)\in\{(300,30),(900,60)\}$ s and $C\in\{60,300\}$ s, with discrete objective
\begin{align}
 \max_{\pi\in\Pi}\quad &\operatorname{mean}_v(r_v(\pi))-0.25\operatorname{SD}_v(r_v(\pi)),\\
 \text{subject to}\quad &\max_v\lambda_v(\pi)\leq b+10^{-9},\\
 &P_{e,\mathrm{val}}(\pi)\geq0.85-10^{-9}.
 \label{eq:select}
\end{align}
SD is population standard deviation. A no-release policy is assigned precision one only for validation feasibility and selection; its measured precision is undefined. Candidates are evaluated on actual releases after evidence consumption and cooldown, not on the count of high-scoring windows.

Begin the threshold set at $\{0,10^{30}\}$. For each validation scenario with $n>0$ fresh nonpositive-window scores, sort ascending retaining ties. Include the zero-indexed order statistic at $\max(0,n-\lfloor m b T_v\rfloor-1)$ for $m\in\{0.25,1,4\}$, plus quantiles 0.95, 0.99, 0.999 and 1.0 using linear interpolation. Union exact candidates across scenarios. Empty scenario lists contribute none. Emit only if $S>\theta$; scores equal to threshold do not emit. After maximizing Eq.~\eqref{eq:select}, prefer greater pooled recall, lower pooled FA/h, greater pooled precision, lexicographically smaller geometry, smaller cooldown, then greater threshold. The other four scorer policies hold the selected anchor geometry and cooldown fixed at that budget; their threshold sets also include the selected anchor threshold.

\paragraph{Validation-matched controls.}
At $b=1.0$, the expanded anchor search unions its threshold sets from all four budgets at the preferred fusion geometry, compatible original thresholds and the fusion threshold. Under the same eligibility constraints, choose an anchor by each rule: (i) at least fusion's validation recall, minimizing pooled rate (ties: higher precision, recall, threshold); (ii) at most fusion's validation rate, maximizing recall; (iii) at least fusion's validation precision, maximizing recall (ties for ii and iii: lower rate, higher precision, threshold). Precision matching requires defined precision for both policies. Infeasible matches remain unmatched; report outcomes on the eligible paired folds. These rules match on validation, not on test outcomes.

\subsection{Immediate and bounded reassessment actions}
The five scorer policies first use immediate mode: at an eligible fresh tick outside cooldown, release if $S>\theta$. The two additional release modes reuse the preferred fused score and geometry/cooldown at $b=1.0$ but independently select thresholds on validation using the same objective and candidate set augmented with the selected fusion threshold.

Fixed wait opens a pending candidate at a fresh tick with $S>0.8\theta$, then reviews at 120 s and emits only if the current causal lookback score exceeds $\theta$. Bounded reassessment immediately emits at a fresh tick with $S>\theta$. Otherwise a fresh tick with $S>0.8\theta$ opens a pending candidate if none exists. Review at 60 and, if necessary, 120 s after opening. A review emits only if the exclusive right index increased since opening, $S>0.9\theta$, and $S>S_{\rm open}+0.10$. A failed final review expires the candidate. Actual emission clears pending state and starts cooldown. All actions check cooldown; timer-only ticks cannot open candidates. In bounded mode, fresh high-score emissions have precedence. Reviews use the current causal lookback, without refitting.

\paragraph{Algorithm 1: EDAR.}
Fit the three stage-balanced models and donor-only encoders on fitting scenarios. For each geometry, build aligned validation reference tails and both joint maxima; fix the anchor-selected geometry/cooldown and select thresholds using validation alone. At deployment, compute only causal scores, maintain host release and pending state, and emit according to the selected mode. After the replay, credit newly consumed evidence and evaluate endpoints. Prediction caches, rolling maxima, reference binary search and a candidate-tick scan implement these steps; no runtime advantage is claimed.

\section{Experimental design}
\subsection{Data, disruptions and split isolation}
AIT-ADS aggregates Wazuh, Suricata and AMiner alerts across eight multistage scenarios \cite{o14,o15}. There are 2,655,821 raw records (2,293,628 Wazuh, 306,635 Suricata and 55,558 AMiner). Normalization retains the first occurrence of each raw-line SHA-1 digest within scenario in source order. The separate raw-count audit found 585 repeated AMiner records and no duplicates removed from the other sources, leaving 2,655,236 alerts. The earlier audit reported three removed known-positive rows; the raw-count audit does not independently establish that label detail. Of 79 annotated stages, 55 map to known-positive alerts. The exact normalized Parquet files and raw wrapper are not distributed in the public verification archive.

All regimes start with 10\% independent record loss and source-specific exponential delays with means 450, 900 and 1,800 s for Wazuh, Suricata and AMiner. Independent delay uses independent draws. Correlated delay multiplies the delays within 600 s blocks by four with probability 0.1, or by $2/3$ otherwise. Outage additionally drops alerts from one randomly chosen source during a sampled 1,800 s interval in event time. The specific random streams and block construction are in the frozen source. These are simulated disruptions, not measurements of production outages.

For each held-out scenario, the next three scenarios in cyclic lexical order are validation scenarios and the remaining four are fitting scenarios. Eight scenarios and three conditions give 24 folds per seed. Seed 9101 is the developmental pilot; seeds 9102 and 9103 provide 48 frozen replication folds. Compared models see the same replay in a given fold. Models are refit and references and thresholds reselected with that fold's assigned fitting and validation scenarios only. The pilot checkpoints were imported without refitting in replication.

The original v13 protocol named unpenalized max fusion primary and anchor preference secondary. After examining the pilot, the precision-oriented follow-up froze preferred fusion versus A at $b=1.0$ as its primary replication comparison and also fixed a practical contrast against A at $b=0.1$. It retained all five scorer families and four budgets and added validation-matched controls and release-mode comparisons. No new-seed test estimate selected those contrasts. The original target of 80\% mapped-stage recall was not attained. Across replication there are 330 mapped-stage observations, 474 all-stage observations and 5,752.105 scenario-hours per policy. As all eight scenarios informed development, new seeds do not identify generalization to independent environments.

\subsection{Uncertainty and archived-outcome reanalysis}
Frozen uncertainty estimates use 10,000 paired bootstrap draws (seed 20261220) resampling the eight scenario IDs with replacement. Keep all seeds, disruptions and stages belonging to a drawn scenario in both members of a comparison. Recompute differences from summed numerator and denominator counts; the 2.5th and 97.5th percentiles of defined draws produce exploratory 95\% intervals. Defined precision or ratio draws alone contribute to relevant intervals. The analysis does not conduct hypothesis tests or imply multiplicity-adjusted significance. Difference directions are named; pp means percentage points. A paired latency comparison includes only stage observations credited by both policies.

We add four retrospective analyses without refitting or rerunning telemetry:
\begin{enumerate}
\item Run DCA on stage-detail records joined by held-out scenario, disruption, seed and stage ID and compare exact credited sets at the same nominal budget.
\item Count gains and losses relative to each policy's strict 0.1-budget credited set, instead of relying only on equal counts.
\item Count held-out folds whose realized FA/h exceeds their own maximum validation-scenario rate, in addition to violations of nominal budget $b$ (criterion $\lambda>b+10^{-9}$).
\item Aggregate the original pilot-only winning-view attribution among fresh and emitted ticks separately. Winners refer to the pre-joint maximum, with ties resolved A, B then C. This diagnostic does not enter scores, routing, fitting or selection. Equivalent replication winner logs are unavailable in the distributed archive.
\end{enumerate}
These are descriptive, post-hoc analyses of the original frozen outcomes rather than preregistered tests or new experiments. The accompanying scripts regenerate them using the public verification archive \cite{archive}.

\subsection{Target-aware Decision Complementarity Audit (DCA)}
\label{sec:dca}
DCA is an offline procedure for any finite collection of policies sharing a mapped episode denominator, deadline, exposure and nominal validation budget. Align records by scenario, disruption, seed and stage ID; require one outcome per observation and policy. For anchor $J_A$, alternative standalone sets $J_B,J_C$ and fused set $J_F$, define $U=J_A\cup J_B\cup J_C$ and $Q=U\setminus J_A$. Additional alternatives extend the union without changing the procedure. Four disjoint outcome classes are
\begin{equation}
\begin{aligned}
G&=Q\cap J_F, & M&=Q\setminus J_F,\\
L&=J_A\setminus J_F, & X&=J_F\setminus U .
\end{aligned}
\end{equation}
These respectively count converted complements, unconverted complements, anchor losses and fusion-only gains. Retained anchor credits and observations missed by all policies complete the partition. Conversion, retention and the change in credited stages are
\begin{equation}
\begin{aligned}
\eta&=|G|/|Q|,\qquad \rho=|J_A\cap J_F|/|J_A|,\\
\Delta_J&=|J_F|-|J_A|=|G|+|X|-|L|.
\end{aligned}
\label{eq:dca}
\end{equation}
The signed gap to the observed union is $|U|-|J_F|=|M|+|L|-|X|$. For target recall $r_\star$, set $h_\star=\lceil r_\star N\rceil$ and
\begin{equation}
\begin{aligned}
q_A&=[h_\star-|J_A|]_+, & q_F&=[h_\star-|J_F|]_+,\\
q_U&=[h_\star-|U|]_+, & \kappa&=\min(|Q|,q_A)/q_A .
\end{aligned}
\label{eq:target}
\end{equation}
Here $[x]_+=\max(x,0)$; all ratios with zero denominators are undefined. $q_U$ counts target credits outside the observed standalone union, not an impossibility bound. Pair $\Delta_J$ with conservative false-release count change $\Delta_F$ and rate change $\Delta_\lambda$; report $\Delta_F/\Delta_J$ only when $\Delta_J>0$. At fixed exposure, a descriptive utility $V(\pi)=|J_D(\pi)|-c_F F(\pi)$ for $c_F\ge0$ gives $V(F)-V(A)=\Delta_J-c_F\Delta_F$. If both differences are positive, the fused policy exceeds the anchor under this particular utility only when $c_F<\Delta_J/\Delta_F$. This algebraic sensitivity threshold is not a measured analyst cost or a deployment recommendation.

Low $\kappa$ suggests testing evidence/views or policies outside the observed union; high $|M|$ with sufficient $|Q|$ motivates examining score conversion and release constraints; $|L|>0$ motivates anchor preservation. These are diagnostic priorities, not causal attribution. Unlike EADD's relaxed geometric ceiling, DCA analyzes realized decisions under their individual schedules; $U$ is not a jointly feasible policy. The identities are elementary; the contribution is the operational, target-aware audit of the aligned credit sets together with cost.

\section{Results}
\subsection{All validation-selected immediate operating points}
\begin{figure}[htbp]\centering
\includegraphics[width=.84\linewidth]{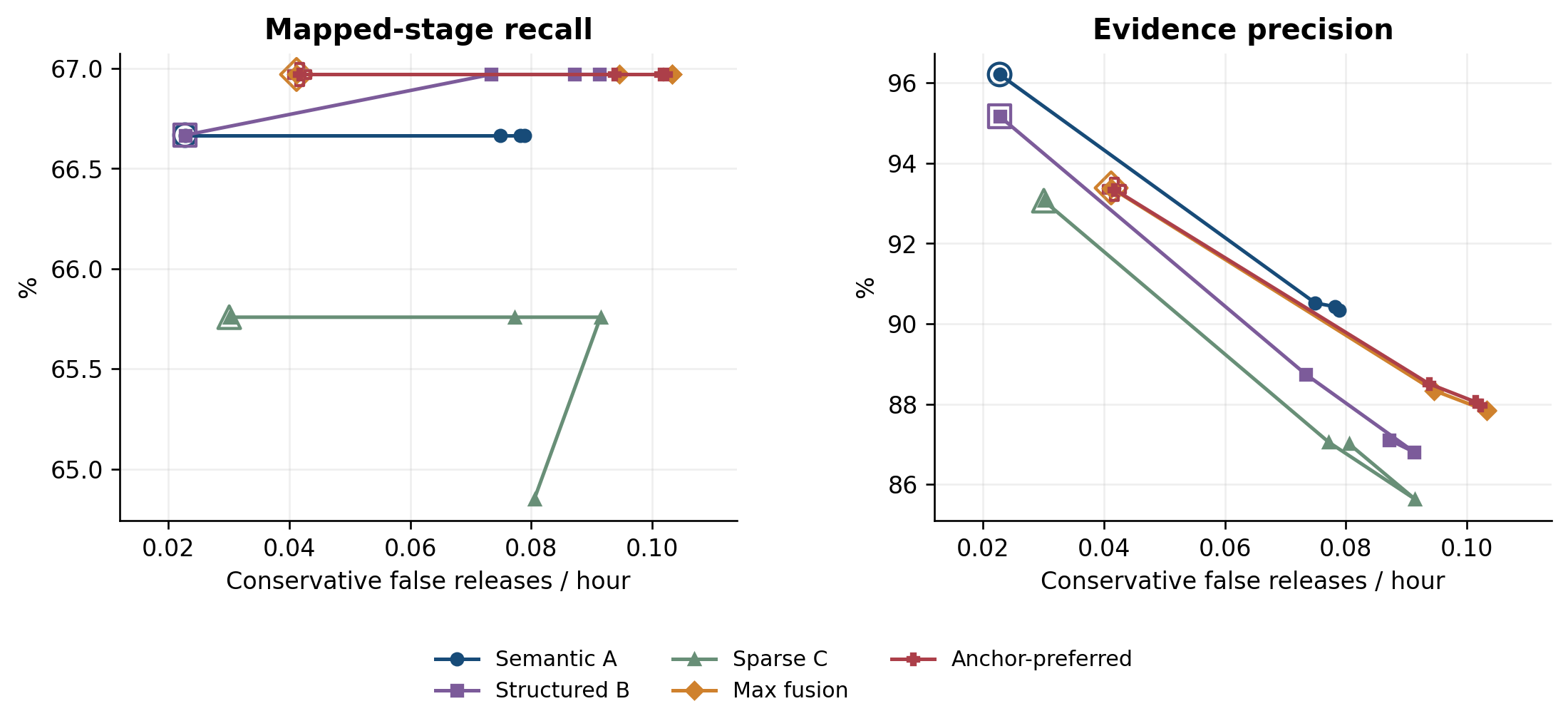}
\caption{Held-out operating points over the four validation budgets in 48 replication folds. Open markers emphasize $b=0.1$. Connecting lines are visual guides over budget order, not test-tuned interpolation.}
\label{fig:frontier}
\end{figure}

Table~\ref{tab:allops} provides every immediate policy at the four budgets. The points in Fig.~\ref{fig:frontier} are separate validation-selected policies, not a test-tuned ROC curve; anchor geometry may vary by budget. Recall varies little compared with false-release burden.

\begin{table}[htbp]\centering
\caption{All 20 immediate-policy operating points on 48 replication folds (330 mapped-stage observations per policy and budget).}\label{tab:allops}
\small\setlength{\tabcolsep}{4pt}
\begin{tabular}{@{}llrrrrrr@{}}
\toprule
Budget & Policy & Hits & Recall (\%) & Prec. (\%) & FA/h & False & Viol. \\
\midrule
0.1 & Semantic A & 220 & 66.67 & 96.21 & 0.02277 & 131 & 5 \\
 & Structured B & 220 & 66.67 & 95.16 & 0.02277 & 131 & 5 \\
 & Sparse C & 217 & 65.76 & 93.06 & 0.03008 & 173 & 6 \\
 & Max fusion & 221 & 66.97 & 93.38 & 0.04120 & 237 & 11 \\
 & Preferred fusion & 221 & 66.97 & 93.35 & 0.04172 & 240 & 11 \\
\midrule
0.387 & Semantic A & 220 & 66.67 & 90.52 & 0.07493 & 431 & 5 \\
 & Structured B & 221 & 66.97 & 88.74 & 0.07336 & 422 & 3 \\
 & Sparse C & 217 & 65.76 & 87.05 & 0.07719 & 444 & 3 \\
 & Max fusion & 221 & 66.97 & 88.34 & 0.09457 & 544 & 5 \\
 & Preferred fusion & 221 & 66.97 & 88.51 & 0.09370 & 539 & 5 \\
\midrule
0.5 & Semantic A & 220 & 66.67 & 90.42 & 0.07823 & 450 & 2 \\
 & Structured B & 221 & 66.97 & 86.81 & 0.09127 & 525 & 3 \\
 & Sparse C & 217 & 65.76 & 85.63 & 0.09144 & 526 & 2 \\
 & Max fusion & 221 & 66.97 & 87.84 & 0.10327 & 594 & 3 \\
 & Preferred fusion & 221 & 66.97 & 88.06 & 0.10135 & 583 & 3 \\
\midrule
1 & Semantic A & 220 & 66.67 & 90.34 & 0.07893 & 454 & 0 \\
 & Structured B & 221 & 66.97 & 87.11 & 0.08710 & 501 & 0 \\
 & Sparse C & 214 & 64.85 & 87.01 & 0.08049 & 463 & 0 \\
 & Max fusion & 221 & 66.97 & 87.84 & 0.10327 & 594 & 0 \\
 & Preferred fusion & 221 & 66.97 & 87.97 & 0.10222 & 588 & 0 \\
\bottomrule
\end{tabular}
\par\smallskip{\footnotesize False = conservative false releases; Viol. = held-out folds exceeding the nominal validation budget, out of 48.\par}
\end{table}

At $b=1.0$, preferred fusion credits 221/330 stages versus A's 220/330. Fusion-minus-A differences are +0.30 pp recall (exploratory 95\% paired percentile interval [0.00,0.91]), $-2.37$ pp precision [$-5.36,-0.85$], and +0.02330 FA/h [0.00799,0.04193]. One extra stage does not establish a recall improvement at equal burden. At $b=0.1$, the same counts (221 vs. 220) are obtained at 93.35\% vs. 96.21\% precision and 0.04172 vs. 0.02277 FA/h. The preference margin does not uniformly outperform the unpenalized max: the preferred version has 240 versus 237 conservative false releases at 0.1, and 588 versus 594 at 1.0. Both variants credit equal numbers of stages.

At $b=1.0$, standalone B credits 221, versus 214 for C. At $b=0.1$, A and B both credit 220 and produce 131 conservative false releases, but B has fewer total releases (2,709 versus 3,454), hence lower evidence precision. Equal stage counts can hide different credit sets and positive-evidence release counts. Within the descriptive 20-point three-objective frontier, define domination as no lower recall or precision and no greater FA/h, with at least one strict improvement. Only A and unpenalized max at $b=0.1$ are nondominated. Same-budget preferred fusion and A at $b=1.0$ do not strictly dominate each other. This is retrospective, not a new deployment-policy selection.

\subsection{DCA: stage complementarity and realized gains (RQ1)}
\begin{table}[htbp]\centering
\caption{Descriptive exact credited-set overlap across budgets. The standalone union does not enforce one joint release schedule or budget.}\label{tab:overlap}
\small\setlength{\tabcolsep}{4pt}
\begin{tabular}{@{}llrrrrrrrr@{}}
\toprule
Cohort & Budget & A & B & C & Union & Max & Pref. & Union\,$\setminus$\,A & Union\,$\setminus$\,Pref. \\
\midrule
Pilot & 0.1 & 117 & 116 & 114 & 117 & 117 & 117 & 0 & 0 \\
 & 0.387 & 117 & 116 & 115 & 118 & 117 & 117 & 1 & 1 \\
 & 0.5 & 117 & 116 & 115 & 118 & 117 & 117 & 1 & 1 \\
 & 1 & 122 & 116 & 114 & 122 & 117 & 117 & 0 & 5 \\
\midrule
Replication & 0.1 & 220 & 220 & 217 & 222 & 221 & 221 & 2 & 1 \\
 & 0.387 & 220 & 221 & 217 & 222 & 221 & 221 & 2 & 1 \\
 & 0.5 & 220 & 221 & 217 & 222 & 221 & 221 & 2 & 1 \\
 & 1 & 220 & 221 & 214 & 222 & 221 & 221 & 2 & 1 \\
\bottomrule
\end{tabular}
\par\smallskip{\footnotesize Pilot: 165 mapped-stage observations; replication: 330. Both fusion policies have identical credited sets at each budget and never credit an observation outside the standalone union.\par}
\end{table}

At every replication budget the three standalone policies credit a union of 222/330 observations, two beyond A. Both fusions credit the same 221 observations, recover one complement and lose no anchor credit. A and the two fused policies each credit identical sets across all four budgets, even as release counts change. The two additional observations both occur in seed 9102: B credits a correlated-delay stage in Wardbeck recovered by fusion; C credits an independent-delay stage in Wilson missed by both fusions. At every replication budget, $|Q|=2$, $|G|=|M|=1$, $|L|=|X|=0$, $\eta=50\%$, $\rho=100\%$. For 80\% mapped-stage recall, $h_\star=264$, $q_A=44$, $q_F=43$, $q_U=42$, and $\kappa=2/44=4.55\%$. Even complete conversion of the observed complement pool would leave 42 target credits outside that pool, not establish an upper bound on alternative fusion.

Preferred fusion adds 109 conservative false releases per net stage at $b=0.1$ and 134 at $b=1.0$. Under the illustrative utility above, the respective break-even costs are $1/109$ and $1/134$ credited-stage units per conservative false release. These ratios are descriptive on the matched evaluated replays; unknown labels and unmeasured analyst workload prevent a causal cost interpretation. Relaxing preferred fusion's budget from 0.1 to 1.0 raises conservative false releases from 240 to 588 with no change in credited stages. In the development pilot at $b=1.0$, $|Q|=0$, $|L|=5$, $|X|=0$ and conversion is undefined; preferred fusion reduces false releases by 336 at a net loss of five stage credits. DCA distinguishes an anchor-retention problem in the pilot from limited observed complementarity in replication.

\subsection{Pilot winner attribution and frozen replication (RQ2)}
Pilot winners of the pre-joint maximum are diagnostic only: at $b=1.0$, A wins 39.77\% of fresh and 95.64\% of emitted ticks without preference, versus 75.55\% and 98.11\% with preference; 953 versus six emitted ticks have tied maxima (ties A/B/C). Joint recalibration and threshold selection can change decisions even when A wins. These figures do not assign causal responsibility or describe replication.

In development, preferred fusion has precision 92.01\% versus A's 75.43\%, FA/h 0.03686 versus 0.15368, and recall 70.91\% versus 73.94\% (117 vs. 122 hits). The precision improvement reverses in both new seeds (91.40\% vs. 92.79\% at 9102, 84.11\% vs. 87.51\% at 9103). Comparing preferred fusion at 1.0 with A at 0.1 yields one net hit but $-8.24$ pp precision [$-12.20,-1.35$] and $+0.07945$ FA/h [0.01003,0.19916], fusion minus anchor. The pilot trade-off does not replicate.

\begin{table}[htbp]\centering
\caption{Validation-matched A and preferred fusion at $b=1.0$, evaluated only on eligible paired folds. Direction A/fusion.}\label{tab:match}
\small\setlength{\tabcolsep}{4pt}
\begin{tabular}{@{}lrrrr@{}}
\toprule
Criterion & Folds & Hits & Prec. (\%) & FA/h \\
\midrule
Recall & 48/48 & 220/221 & 90.38/87.97 & 0.07841/0.10222 \\
Rate & 48/48 & 220/221 & 90.38/87.97 & 0.07841/0.10222 \\
Precision & 46/48 & 211/212 & 91.01/88.64 & 0.07220/0.09579 \\
\bottomrule
\end{tabular}
\par\smallskip{\footnotesize Precision matching excludes two infeasible folds; its denominator is 317 mapped-stage observations.\par}
\end{table}

Matching is feasible in 48/48 folds for recall or rate and 46/48 for precision. Fusion adds one stage relative to each matched anchor, but precision is lower and realized rate higher. Validation matching does not guarantee held-out equality. The archived pilot winner and replication-contrast figures and complete 16-row DCA table are available in ancillary results and the public verifier.

\subsection{Validation budget transfer (RQ3)}
\begin{table}[htbp]\centering
\caption{Validation-to-test rate transfer at the endpoint budgets (48 folds per row).}\label{tab:transfer}
\small\setlength{\tabcolsep}{4pt}
\begin{tabular}{@{}llrrrr@{}}
\toprule
Budget & Policy & Max val. & Max test & Viol. & Above own val. \\
\midrule
0.1 & Semantic A & 0.06672 & 0.15846 & 5 & 13 \\
 & Structured B & 0.06671 & 0.17773 & 5 & 14 \\
 & Sparse C & 0.08364 & 0.25002 & 6 & 16 \\
 & Max fusion & 0.06952 & 0.25002 & 11 & 19 \\
 & Preferred fusion & 0.06672 & 0.25002 & 11 & 18 \\
\midrule
1 & Semantic A & 0.33371 & 0.87570 & 0 & 13 \\
 & Structured B & 0.41700 & 0.82566 & 0 & 13 \\
 & Sparse C & 0.20909 & 0.79230 & 0 & 15 \\
 & Max fusion & 0.37543 & 0.89238 & 0 & 18 \\
 & Preferred fusion & 0.37543 & 0.87570 & 0 & 17 \\
\bottomrule
\end{tabular}
\par\smallskip{\footnotesize Maximum rates are FA/h across folds and validation scenarios as applicable. Viol. counts test folds above $b$; Above own val. counts test folds above the maximum in their own three validation scenarios ($10^{-9}$ tolerance).\par}
\end{table}

For $b=0.1$, preferred fusion and max fusion each exceed the nominal test budget in 11/48 folds, against 5/48 for A and B and 6/48 for C. The worst held-out rates for preferred fusion and A are 0.25002 and 0.15846 FA/h. The preferred variant's held-out rate exceeds the maximum of its own three validation-scenario rates in 18/48 strict-budget folds (13/48 for A). These violations occur even though the global maximum validation rate across the 48 strict-budget folds is under the budget. At $b=1.0$ every policy complies in the 48 held-out folds, but their burdens differ. Compliance on this finite benchmark is not a guarantee.

\begin{table}[htbp]\centering
\caption{Replication by disruption regime at budget 1.0; A and preferred fusion.}\label{tab:condition}
\small\setlength{\tabcolsep}{4pt}
\begin{tabular}{@{}lrrrr@{}}
\toprule
Condition & Mapped & Hits A/F & Prec. A/F (\%) & FA/h A/F \\
\midrule
Independent & 110 & 72/72 & 90.96/87.98 & 0.09179/0.12726 \\
Correlated & 110 & 76/77 & 87.91/82.96 & 0.05893/0.09075 \\
Outage & 110 & 72/72 & 90.92/90.74 & 0.08606/0.08866 \\
\bottomrule
\end{tabular}
\par\smallskip{\footnotesize A = semantic anchor; F = anchor-preferred fusion. Precision and rate are pooled within each group.\par}
\end{table}

Table~\ref{tab:condition} reports the condition breakdown. Preferred fusion gains one stage in correlated delay (77 vs. 76 of 110) and matches A's 72/110 in independent and outage conditions. Its conservative rate is higher in every regime; precision differences vary. All these results are conditional on the selected scenario mix and disruption definitions.

At $b=1.0$, A emits 4,698 times with 454 conservative false releases; preferred fusion emits 4,886 times with 588 conservative false releases. Both have 10 strict false releases. All 134 excess conservative releases are unknown-containing nonpositive releases (444 vs. 578). At $b=0.1$ both have three strict false releases, and 128 versus 237 unknown-containing false releases. Therefore the burden difference is label-sensitive. Unknown labels cannot establish whether these actions are truly benign, harmful, relevant to attacks or operationally useful.

\subsection{Do bounded reviews improve decisions? (RQ4)}
\begin{table}[htbp]\centering
\caption{Release-mode comparison on the preferred fused score at $b=1.0$ (48 folds; 330 mapped-stage observations).}\label{tab:release}
\small\setlength{\tabcolsep}{4pt}
\begin{tabular}{@{}lrrrrrrr@{}}
\toprule
Mode & Hits & Prec. (\%) & FA/h & Emits & Starts & Checks & Pending emits \\
\midrule
Immediate & 221 & 87.97 & 0.10222 & 4886 & 0 & 0 & 0 \\
Fixed wait & 212 & 87.47 & 0.04190 & 1924 & 3487 & 3487 & 1924 \\
Bounded reassessment & 221 & 88.07 & 0.10205 & 4919 & 1125 & 2107 & 109 \\
\bottomrule
\end{tabular}
\par\smallskip{\footnotesize Pending emits are releases while pending, including later immediate high-score emissions; they do not count unique stage rescues.\par}
\end{table}

At budget 1.0, fixed waiting cuts FA/h from 0.10222 to 0.04190 but credits 212 rather than 221 mapped-stage observations at 900 s; immediate-minus-fixed recall is +2.73 pp [0.93,4.76] in the archived exploratory contrast. The bounded policy credits 221 with precision 88.07\% versus 87.97\% for immediate fusion. It starts 1,125 pending candidates, performs 2,107 review checks and counts 109 releases with a preexisting pending state. That counter includes fresh high-score emissions while pending; it does not equal the number of unique stages rescued by review.

At 300 s, the same releases credit 178/330 for A (53.94\%), 179 for immediate fusion (54.24\%), 181 for fixed wait (54.85\%), and 179 for bounded reassessment (54.24\%). Fixed waiting is not uniformly worse at the earlier deadline; bounded reassessment supplies no net gain in total stages. Median detected-only latencies in seconds (first and third quartiles) are 91 [49,253] for A, immediate fusion and reassessment, and 159.5 [131,214] for fixed waiting. The 90th percentiles are 461.8, 458.0, 458.0 and 371.6 s, respectively. In 212 observations credited by both immediate fusion and fixed wait, median paired immediate-minus-fixed latency is $-60$ s (IQR [$-120$,0]). These conditional summaries cannot characterize missed-stage latency. Since modes have separately selected thresholds, the effect combines the release rule with its operating point rather than isolating fixed-threshold waiting.

\section{Discussion and conclusion}
Decision-level complementarity is distinct from score diversity: a complementary score can win frequently without adding a timely credited action. The observed standalone union covers just 4.55\% of the 44-credit target gap; its converted half yields a costly net gain. DCA makes this limitation visible and helps prioritize additional evidence representations or policies rather than repeated threshold relaxation. This is not proof that another fusion function cannot recover stages outside the union. EDAR's empirical calibration does not guarantee release rates under dependent or shifted observations, and bounded review confers no net stage gain in replication. The study contributes an implementable policy, a reusable diagnostic algorithm and a negative empirical finding; it does not establish a superior detector.

\paragraph{Limitations and future work.}
Eight scenarios informed development. The 48 new-seed folds vary simulated disruptions within that scenario population, not independent environments. Exploratory paired intervals over eight clusters do not establish significance or noninferiority. Reference self-inclusion, unknown labels, a fixed anchor margin and finite threshold search limit calibration and cost interpretation. The chosen sparse view is not an independently trained hard-negative expert. No isolated recalibration ablation, scenario-held-out reference sensitivity, matched external detector or cross-domain benchmark was run. Release-mode thresholds differ, so mode comparisons do not isolate waiting. Exact emitted indices, fitted matrices and full replays were not independently regenerated. Prospective evaluation should test nonredundant evidence, blocked calibration, same-threshold review and independent populations. These are future directions, not demonstrated improvements.

\paragraph{Data, code and reproducibility.}
AIT-ADS is public \cite{o15}. The V13 archive \cite{archive} provides frozen model and protocol code, dependencies, execution instructions, 24 pilot checkpoints, 72-fold core and matched results, stage records and audit scripts. An integrity audit matched 28 frozen code/protocol files; independent endpoint checks covered eight scenario durations, 1,440 core and 238 matched fold endpoints, 480 pilot rows and 480 aggregate operating points. At $b=1.0$, pooled exposure 5,752.105 hours verifies $454/T=0.07893$ and $588/T=0.10222$ for A and preferred fusion. Exact normalized Parquets and the raw wrapper are not redistributed; obtaining them from the author, subject to permission, is necessary for exact replay. Hash and endpoint checks establish consistency, not independent execution or verification of release attribution.

The public EDAR/DCA verifier \cite{edarcode} checks 148 frozen file hashes, regenerates nine CSV summaries and three figures, and compares all nine CSVs to archived snapshots. All checks passed against the public archive. From the verification directory after extracting the V13 archive, install dependencies with \texttt{python -m pip install -r requirements.txt} and run \texttt{python verify\_edar.py --archive /path/to/verification --out reproduced}. The full scenario-level subgroup summaries, all budgets, matched results, pilot attribution, DCA source and detailed implementation trace are preserved in the archive and ancillary materials. No model fitting or telemetry replay is performed by this verifier.

\paragraph{Use of generative AI tools.}
ChatGPT was used for manuscript editing and grammar checking. It also assisted with research code and analysis and verification of archived experimental results. The author ran the Colab experiments and is responsible for the methods, numerical claims, references and final submitted content.

\FloatBarrier

\end{document}